%% file: menon27rss.tex
\RequirePackage{fix-cm}
\documentclass[conference]{IEEEtran}
\usepackage{times}
\usepackage[numbers]{natbib}
\usepackage{multicol}
\usepackage{amsmath,amssymb,bm}
\usepackage{graphicx,booktabs}
\usepackage{xcolor}
\usepackage{tikz}
\usetikzlibrary{arrows.meta,calc,positioning}

\usepackage{balance}
\usepackage[bookmarks=true]{hyperref}

\hypersetup{pdfauthor={},pdfsubject={},pdfkeywords={Robotics, Scene Graphs, Representation Learning},pdftitle={HSGC-Explore: Incremental Hierarchical Scene Graph Completion for Embodied Exploration}}
\title{HSGC-Explore: Incremental Hierarchical Scene Graph Completion for Embodied Exploration}
\author{
  Rohit Menon \and Saksham Gautam \and Maren Bennewitz
}\begin{document}
\maketitle
\def\thefootnote{}\footnotetext{All authors are with the Humanoid Robots Lab, University of Bonn, Germany.
    R. Menon and M. Bennewitz are further affiliated with the Lamarr Institute and the Center for Robotics, Bonn.
    This work was partially funded by the Deutsche Forschungsgemeinschaft (DFG, German Research Foundation) under Germany’s Excellence Strategy, EXC-2070 -- 390732324 -- PhenoRob, under grant 459376902 – AID4Crops, and by the BMBF within the Robotics Institute Germany, grant No. 16ME0999.
}
 \renewcommand{\thefootnote}{\arabic{footnote}}

\begin{abstract}
To explore unseen homes effectively, a service robot must reason beyond its current field of view (FoV). Hierarchical scene graphs (HSGs) compactly represent mapped spaces, yet relying only on already observed structure offers no guidance toward undiscovered rooms. Existing methods struggle in closed-loop exploration: dense semantic completion incurs heavy compute, while graph completion via diffusion or LLM queries introduces high latency, making both unsuitable for incremental online embodied exploration.
We present \mbox{HSGC} and \mbox{HSGC-Explore}, an incremental hierarchical scene graph completion model and belief-guided exploration planner. At each step, \mbox{HSGC} updates room and furniture beliefs from single-view FoV graphs capturing visible structure, furniture, small objects and relations. Using the number of rooms as a coarse prior helps the model bound how many rooms remain and anticipate plausible furniture, without requiring floor plans or room layouts. By dropping cross-view graph association our approach avoids error-prone matching across frames, while within-view room groupings preserve local context. Our recurrent memory infers room context first and then predicts plausible room furniture. In evaluation, \mbox{HSGC} runs in 8.36\,ms per step, improves unseen furniture and room discovery over graph-merging baselines without cross-view tracking, and \mbox{HSGC-Explore} raises furniture-coverage AUC over observed-only exploration across 100 unseen apartments.
\end{abstract}
\IEEEpeerreviewmaketitle

\section{Introduction}
When deployed in an unseen home, a service robot must explore efficiently to discover rooms and furniture within a limited action budget. Because rooms and furniture follow recurring patterns, partial observations can guide faster predictions of what lies beyond the current field of view. Similar to how humans organize spatial memory into structured representations of places, objects, and their relationships~\cite{epstein2017cognitive}, hierarchical scene graphs (HSGs) provide an expressive abstraction of observed areas. However, relying solely on already observed parts of an HSG leaves the robot without guidance regarding unexplored rooms or occluded furniture. By predicting the missing components of the scene graph, we can provide the exploration planner with explicit hypotheses about unseen room layouts and object locations, enabling it to actively prioritize regions likely to contain task-relevant structure. While prior work has leveraged volumetric scene completion to guide active exploration~\cite{schmid2022scexplorer}, maintaining dense 3D grids requires significant memory and repeated ray-casting updates as the robot's trajectory expands.
\begin{figure}[t]
  \centering
  \resizebox{0.99\columnwidth}{!}{\input{figures/rss_hsg_world_loop_tikz.tex}}
  \caption{Exploration guided by graph completion.
  Each FoV graph updates the associative memory at every step.
  The decoder uses this memory together with coarse apartment priors to predict
  the scene belief. The planner ranks viewpoints from those predictions and
  navigates through sensed free space.}
  \label{fig:hsg-world-loop}
\end{figure}
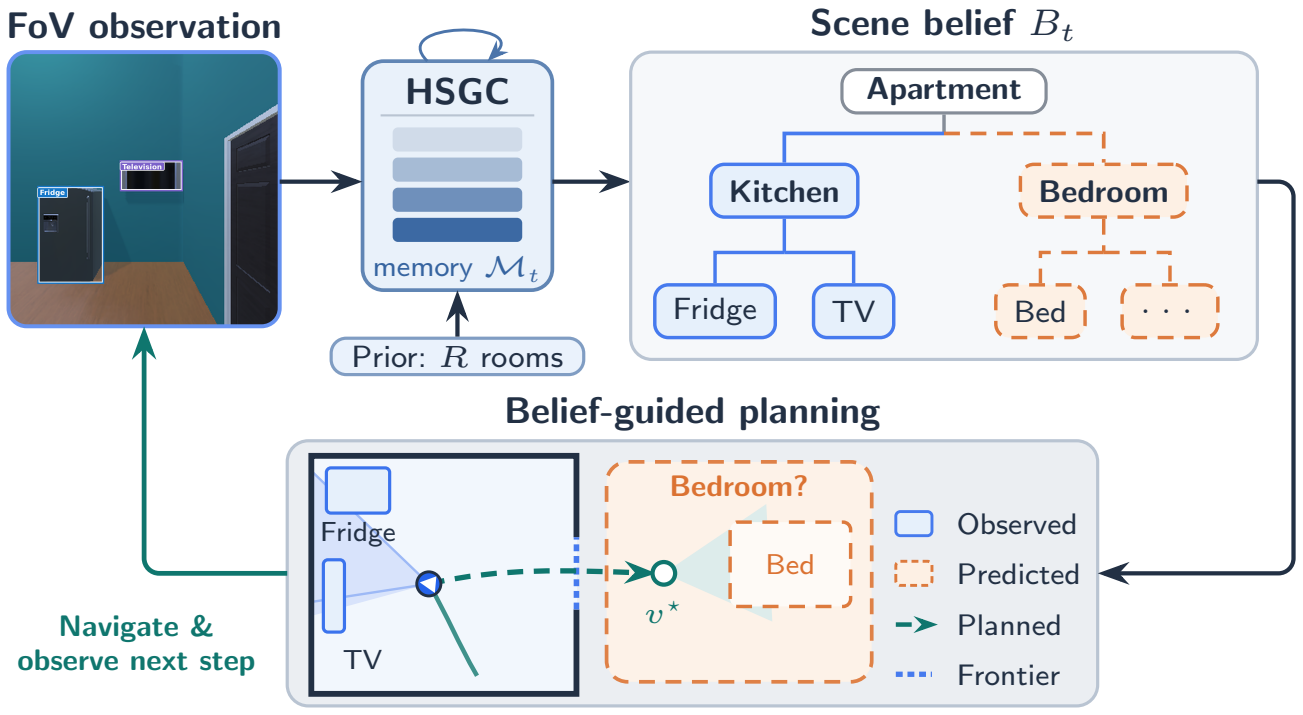
To overcome these computational bottlenecks, we introduce \mbox{HSGC} and \mbox{HSGC-Explore} (Fig.~\ref{fig:hsg-world-loop}) for hierarchical scene graph completion and active exploration. Rather than maintaining dense 3D completion grids or relying on cross-view object tracking, \mbox{HSGC} builds a compact belief over the home from partial field-of-view observations using only the number of rooms~$R$ as a coarse prior. It groups entities observed together within each view to preserve local context, infers room-level structure first, and then predicts plausible 3D furniture and uncertainties conditioned on each room. \mbox{HSGC-Explore} uses these structured beliefs to guide exploration action while raw depth sensing handles collision-free navigation. The main contributions of this work are:
\begin{itemize}
 \item We formulate hierarchical scene graph completion from partial field-of-view observations without cross-view object association, relying only on the total number of rooms as a coarse prior.
 \item We propose \mbox{HSGC}, a streaming completion model that accumulates within-view room groupings in memory and hierarchically predicts room layouts, 3D furniture, and calibrated uncertainties.
 \item We develop \mbox{HSGC-Explore}, a belief-guided exploration planner, and demonstrate in ProcTHOR~\cite{deitke2022procthor} that its structured predictions run in real time and uncover unseen furniture earlier than observed-only baselines.
\end{itemize}

We structure our evaluation around two hypotheses that test where graph completion delivers real value during exploration. First, we hypothesize that without cross-view object tracking, an incremental memory guided only by the number of rooms can match an oracle accumulated graph on previously seen furniture while uncovering more never-seen furniture with reliable confidence estimates. Second, we expect that under realistic sensing and action limits, better exploration comes primarily from anticipating room layouts and the furniture distribution rather than predicting exact 3D coordinates.

\section{Related Work}
Existing approaches to predicting unseen indoor environments differ in the spatial representations they complete, each carrying trade-offs for active furniture discovery in homes.

Dense semantic scene completion predicts voxel occupancy and labels from single depth views in SSCNet~\cite{song2017sscnet}, sequential frames in EmbodiedOcc~\cite{wu2025embodiedocc}, and volumetric NBV in SC-Explorer~\cite{schmid2022scexplorer}. Dense 3D scene prediction causes increase in memory and ray-casting cost with explored volume while omitting room- and instance-level structure.

Generative layout methods such as DiffuScene~\cite{tang2024diffuscene} and MiDiffusion~\cite{hu2026midiffusion} synthesize furniture inside known room boundaries, whereas Hu~\emph{et al.}~\cite{hu2026scenegraphprediction} apply diffusion to partial 3D scene graphs to predict unseen rooms, connectivity, and objects. Because Hu~\emph{et al.}\ assume an already-fused static partial graph with resolved node identities and run iterative denoising, repeated per-step replanning is expensive. Our model instead runs single-pass streaming inference directly over unassociated FoV graph sequences.

Among robotic scene-graph planners, HOV-SG~\cite{werby2024hovsg} and SG-Nav~\cite{yin2024sgnav} construct hierarchies strictly from past observations and cannot anticipate undiscovered rooms, while Scene Graph Memory~\cite{kurenkov2023modeling} and HSGNav~\cite{liao2026hsgnav} assume static furniture is already mapped and predict only object relocation or small-object anchors. Closest to our work, SGImagineNav~\cite{hu2026sgimaginenav} prompts a VLM on bird's-eye occupancy projections to imagine unseen regions inside a hierarchical graph. However, SGImagineNav relies on cross-view tracking to maintain a persistent global graph, incurs LLM querying latency, and outputs uncalibrated symbolic room cues for single-object search rather than calibrated furniture-set counts, metric bounds, and uncertainty. \mbox{HSGC-Explore} instead learns streaming evidential graph completion without cross-view IDs and isolates whether number of rooms, room layouts, or predicted furniture boxes drive embodied exploration.

\section{Problem Formulation}
We consider a robot exploring an unseen single-floor home to build a semantic understanding of its rooms and furniture. We model the apartment as a hierarchical scene graph $\mathcal G=(\mathcal V,\mathcal E)$ spanning five semantic levels: an apartment root, rooms, structural elements (walls, doors, and windows), furniture, and small objects. Each node $i\in\mathcal V$ has a semantic category~$c_i$, hierarchy level $\lambda_i$, and 3D geometry (a planar footprint for rooms, or a 3D axis-aligned bounding box $\bm b_i\in\mathbb{R}^6$ for furniture and structure), while directed edges in~$\mathcal E$ capture hierarchical containment and spatial relations such as support, proximity, and adjacency.

At step $t$, the robot observes only a local field-of-view graph $\mathcal G_t^{\mathrm{FoV}}=(\mathcal V_t,\mathcal E_t)$ of currently visible entities and relations. Room nodes, room footprints, and cross-room structure are not directly observed in $\mathcal G_t^{\mathrm{FoV}}$; instead, visible entities within the same room share a temporary per-frame room group indicating common room membership without requiring persistent cross-view object IDs.

Given the observation history $\mathcal O_{1:t}=(\mathcal G_1^{\mathrm{FoV}},\ldots,\mathcal G_t^{\mathrm{FoV}})$ and coarse apartment metadata, specifically the number of rooms~$R$, the model infers a structured belief $B_t$ over all $R$ rooms and their furniture~(detailed in Section~\ref{sec:completion}). For each room $r\in\{1,\ldots,R\}$, $B_t$ estimates its room type and planar footprint together with its constituent furniture items (each item's semantic class and 3D bounding box). During exploration, the robot moves through obstacle-free space using depth measurements within a fixed step budget. It uses $B_t$ to score candidate viewpoints to uncover unseen furniture. Candidate actions are ranked by expected information gain normalized by travel cost, favoring those that expose unmapped space, verify likely furniture, or reach predicted rooms (detailed in Section~\ref{sec:planner}).

\section{Incremental Hierarchical Completion}
\label{sec:completion}
\begin{figure*}[t]
  \centering
  \resizebox{0.85\textwidth}{!}{\input{figures/rss_completion_architecture_tikz.tex}}
  \caption{Room and furniture completion. The relation-aware graph encoder pools
  visible nodes into one token per group. Coarse apartment priors (number of rooms $R$,
  and optional area $A$) form a separate global token. Tokens $\bm Z_t$ update the
  recurrent state $\mathcal M_{t-1}$, and both decoders query the resulting history
  $\widetilde{\bm Z}_{1:t}$ (dashed arrows). The index set $\mathcal S_{t,r}$
  specifies which memory tokens room query $r$ can attend to, and room latent
  $\bm q_{t,r}$ conditions furniture slot queries $\bm q^{(0)}_{r,m}$.}
  \label{fig:completion-architecture}
\end{figure*}
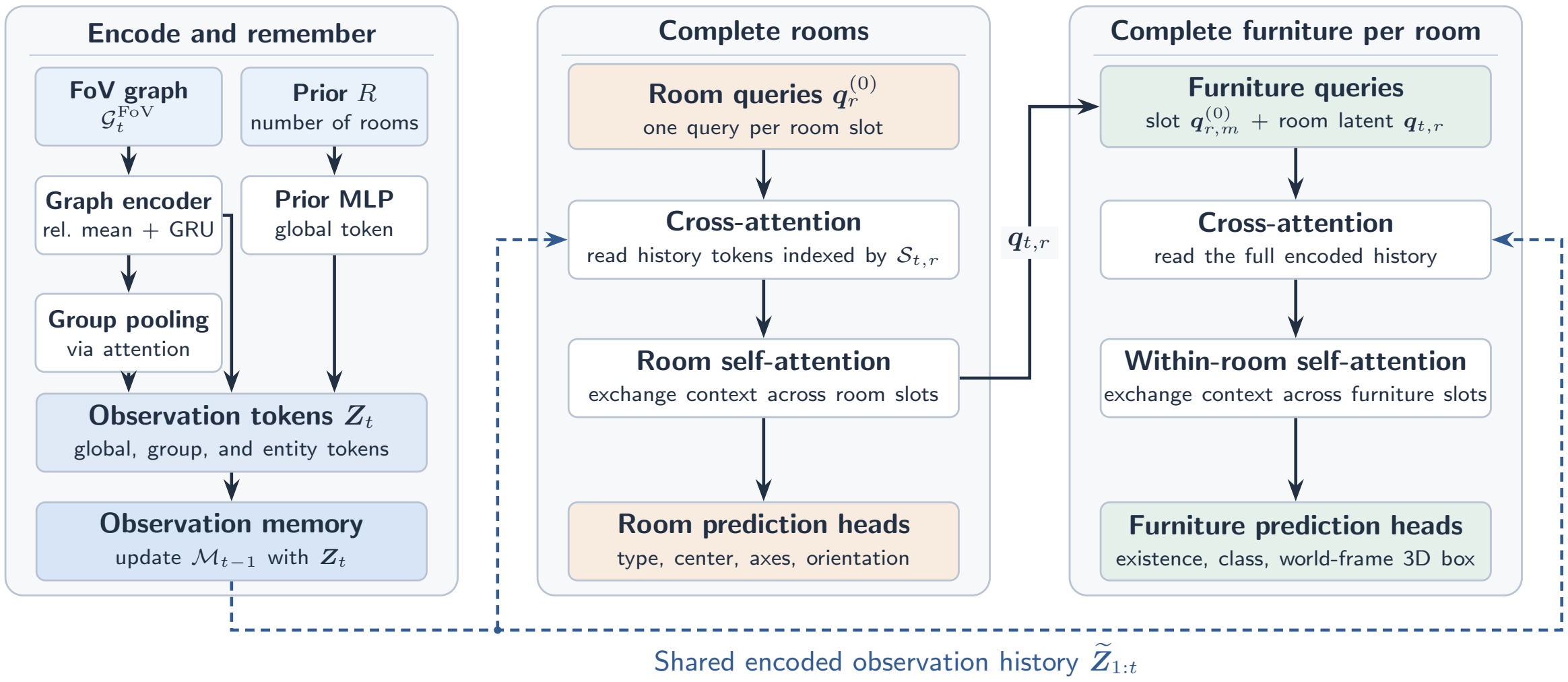

Our model updates its scene belief after every view without re-encoding the full trajectory from scratch (Fig.~\ref{fig:completion-architecture}). Each field-of-view graph~$\mathcal G_t^{\mathrm{FoV}}$ is encoded into compact room-group tokens and appended to a recurrent memory that keeps past observations accessible. Because room layout and size constrain what furniture can fit, the decoder infers the $R$ rooms first and then predicts furniture inside each room conditioned on its room representation and the shared memory.

We allocate $R_{\max}$ room slots in the model out of which the first $R$ are active when number of room prior is given, and for each room we allocate $M$ furniture slots. The completion network $f_\theta$ then predicts
\begin{equation}
 B_t=f_\theta(\mathcal O_{1:t},R)
 =\big\{(\hat y_{t,r},\{\hat z_{t,r,m}\}_{m=1}^{M})\big\}_{r=1}^{R},
 \label{eq:belief}
\end{equation}
where each room prediction $\hat y_{t,r}$ specifies room type, planar center, footprint axes, and orientation, and each furniture slot $\hat z_{t,r,m}$ predicts existence probability, category, and 3D bounding box so the predicted furniture count adapts to each room.

\subsection{Field-of-View Graph Encoding}
Node categories, 3D boxes, and local relations provide complementary room cues, such as chairs clustered around a dining table.
Small objects serve only as contextual clues (for example, kitchenware suggesting a kitchen) and are used as inputs rather than prediction targets.
For each visible node~$i$, we sum learned category and hierarchy-level embeddings with a multilayer perceptron (MLP) encoding of its 6D box~$\bm b_i$:
\begin{equation}
 \bm h_i^{(0)}=E_{\mathrm{cat}}(c_i)+E_{\mathrm{lev}}(\lambda_i)
 +\mathrm{MLP}_{\mathrm{box}}(\bm b_i).
\end{equation}
Two relation-aware message-passing layers ($\ell\in\{0,1\}$) then aggregate incoming directed edges $\mathcal E_i=\{(j,\rho,i)\}$ with relation type $\rho$ and update node states via a gated recurrent unit (GRU):
\begin{alignat}{2}
 &\bm\mu_i^{(\ell)} &&{}={} \operatorname{mean}_{(j,\rho,i)\in\mathcal E_i}
 \mathrm{MLP}_{\mathrm{edge}}\!\bigl([\bm h_j^{(\ell)},\bm h_i^{(\ell)},E_{\mathrm{rel}}(\rho)]\bigr),\\
 &\bm h_i^{(\ell+1)} &&{}={} \mathrm{GRU}\!\bigl(\bm\mu_i^{(\ell)},\bm h_i^{(\ell)}\bigr),
\end{alignat}
with $\bm\mu_i^{(\ell)}=\bm 0$ when $\mathcal E_i$ is empty. Rather than storing a token for every visible object, each per-frame room group $\mathcal V_g$ is summarized into a single token using learned attention weights $\xi_i=\bm w^\top\tanh(W\bm h_i+\bm\beta_{\mathrm{pool}})$:
\begin{equation}
 \bm e_g=\sum_{i\in\mathcal V_g}
 \frac{\exp(\xi_i)}{\sum_{j\in\mathcal V_g}\exp(\xi_j)}\bm h_i.
\end{equation}
Combined with a global token for number of room $R$ and any ungrouped visible nodes, these tokens receive type and step embeddings to form the frame token sequence $\bm Z_t$.

\subsection{Associative Memory and Streaming Inference}
A robot often sees a room in separate pieces across time or returns to an area visited earlier. Keeping token order and per-frame groupings preserves what was observed together and when each observation happened.
To process this growing stream efficiently, we use Memory Caching~\cite{behrouz2026memorycaching}. Incoming tokens are grouped into eight-token segments, and the recurrent state is checkpointed at segment boundaries while blending cached segment summaries with the active segment through a learned gate. At step $t$, we update the memory from the previous state $\mathcal M_{t-1}$ and only the new tokens $\bm Z_t$:
\begin{equation}
 (\mathcal M_t,\widetilde{\bm Z}_t)
 =\operatorname{Append}_\theta(\mathcal M_{t-1},\bm Z_t).
\end{equation}
Here $\mathcal M_t$ stores the active segment and cached checkpoints (cleared at the start of each episode), and $\widetilde{\bm Z}_t$ holds the updated token representations. Earlier views do not need to be re-encoded at every step, and cross-attending over $\widetilde{\bm Z}_{1:t}=(\widetilde{\bm Z}_1,\ldots,\widetilde{\bm Z}_t)$ scales linearly with trajectory length while matching full-history replay up to floating-point precision.

\subsection{Memory-Conditioned Hierarchical Set Decoder}
Room types and footprints narrow down both neighboring rooms and plausible furniture, so we decode rooms first and then furniture.

\textbf{Room decoding.} We consider two memory-access strategies for room decoding: \textbf{Local-Seq} (our main tracker-free approach), where every room query can attend across the full encoded history $\widetilde{\bm Z}_{1:t}$, and \textbf{Persistent-ID-Seq} (a reference baseline with persistent cross-view room IDs), where already-seen room queries are restricted to their matched room tokens. Local-Seq is central to our approach because it avoids error-prone cross-view room/object tracking and lets the model infer room structure directly from within-view groupings, world-frame boxes, and number of room $R$.

For each of the $R$ active room queries $\bm q^{(0)}_r$ ($r\in\{1,\ldots,R\}$), cross-attention first reads a query-specific token subset $\mathcal S_{t,r}$ from $\widetilde{\bm Z}_{1:t}$:
\begin{equation}
 \bm q'_{t,r}=\operatorname{CrossAttn}
 \bigl(\bm q^{(0)}_r,\widetilde{\bm Z}_{1:t}[\mathcal S_{t,r}]\bigr).
\end{equation}
In Local-Seq, $\mathcal S_{t,r}$ includes all valid history tokens for every room query; in Persistent-ID-Seq, queries matched to observed rooms attend only to their own group tokens and the global prior token, while queries for unseen rooms attend to all history. Self-attention across $\bm q'_{t,1:R}$ then shares apartment-level context to form final room latents $\bm q_{t,r}$, which predict each room's attributes $\hat y_{t,r}$.

\textbf{Furniture decoding.} For each room $r$, each of its $M$ furniture slots combines a learned slot query $\bm q^{(0)}_{r,m}$ with the parent room latent $\bm q_{t,r}$ and cross-attends to the full memory~$\widetilde{\bm Z}_{1:t}$:
\begin{equation}
 \bm u_{t,r,m}=\operatorname{CrossAttn}\!\bigl(\bm q^{(0)}_{r,m}+\bm q_{t,r},
 \widetilde{\bm Z}_{1:t}\bigr).
\end{equation}
Self-attention within each room's $M$ slots models co-occurring furniture and local arrangements (such as chairs near a table) before predicting $\hat z_{t,r,m}$.

\subsection{Factorized Predictive Uncertainty}
Because partial views leave multiple layouts plausible, the planner needs calibrated uncertainty in a single pass across discrete and continuous predictions.

\textbf{Discrete attributes.} Using evidential classification~\cite{sensoy2018evidential}, a $C$-class head outputs class logits $\bm\eta$ and a concentration logit $b$, defining a Dirichlet distribution with mean $\bm p=\operatorname{softmax}(\bm\eta)$, total concentration $s=C+\operatorname{softplus}(b)$, and $\bm\alpha=s\bm p$. Binary furniture existence similarly uses mean $p=\operatorname{sigmoid}(\eta)$ and $\operatorname{Beta}(sp,s(1-p))$ with $s=2+\operatorname{softplus}(b)$, giving epistemic uncertainties $C/s$ and $u=2/s$.

\textbf{Continuous geometry.} Room centers and 3D furniture boxes use factorized Laplace distributions (predicting location and scale). Room major and minor footprint axes use log-space Laplace so uncertainty scales with room size, while room orientation uses an axial von Mises distribution invariant to $180^\circ$ ($\pi$-radian) rotations.

\subsection{Training and Supervision}
Because rooms and furniture form unordered sets, we train with two-stage Hungarian matching. In Local-Seq, all~$R$ room queries are matched to ground-truth rooms without cross-view IDs using room class probability, scale-normalized footprint/centroid error (divided by target room major axis), and a $\pi$-periodic orientation cost. In Persistent-ID-Seq, observed rooms are anchored by persistent IDs while unmatched rooms are assigned via Hungarian matching. Within matched rooms, the $M$ furniture queries are matched to target furniture by class and 3D box error, with extra slots supervised as absent ($p^{\mathrm{exist}}\to 0$).

The training loss combines evidential digamma terms $\psi(s)-\psi(\alpha_c)$, error-weighted concentration penalties to discourage overconfident errors, and continuous likelihoods. To encourage consistent room inventories without duplicate or missing furniture slots, we also supervise noisy-or class presence $\hat p_{r,c}$ and expected furniture count $\hat N_r$:
\begin{align}
 \hat p_{r,c}&=1-\prod_{m=1}^M(1-p_{r,m}^{\mathrm{exist}}p_{r,m,c}),\\
 \hat N_r&=\sum_{m=1}^M p_{r,m}^{\mathrm{exist}},
\end{align}
together with dense map losses on an auxiliary $128\times 128$ grid used during training.

\section{Exploration Planner}
\label{sec:planner}
To discover furniture under an action budget while avoiding collisions, \mbox{HSGC-Explore} (Fig.~\ref{fig:hsg-world-loop}) separates depth-based navigation on a 2D occupancy grid from semantic viewpoint selection over belief~$B_t$. The robot executes discrete steps ($0.25$\,m forward, $\pm 90^\circ$ turns). Candidate viewpoints $v=(x,y,\theta)$ pair unvisited frontier or sampled interior cells $(x,y)$ with cardinal headings $\theta\in\{0^\circ,90^\circ,180^\circ,270^\circ\}$; $L(v)$ is the shortest-path cost in primitive steps, and $\mathcal C(v)$ contains currently unknown cells inside $v$'s $90^\circ$ frustum within depth range:
\begin{equation}
 U(v;w)=\frac{\sum_{\bm x\in\mathcal C(v)}w(\bm x)}{L(v)+L_0},
\end{equation}
where $L_0>0$ avoids favoring nearby turns.

At each replanning step, the planner selects among four viewpoint actions: (1)~\emph{explore unseen rooms}, scoring frontiers via $U(v;w_{\mathrm{room}})$ where $w_{\mathrm{room}}(\bm x)$ adds Gaussian bonuses (weighted by room confidence) around unvisited predicted room centers $\hat{\bm\mu}_{t,r}$ so the robot faces into hypothesized rooms; (2)~\emph{inspect unverified furniture}, scoring viewpoints facing predicted items $h=(r,m)$ ($p_h^{\mathrm{exist}}\ge\tau$) unmatched by observed objects via $\sum_h p_h^{\mathrm{exist}}(0.5+u_h^{\mathrm{exist}})/(L(v)+L_0)$, using existence uncertainty $u_h^{\mathrm{exist}}=2/s$; (3)~\emph{explore frontiers}; and (4)~\emph{inspect local regions}, both using uniform weights ($w(\bm x)=1$). Episodes end only when no reachable viewpoints remain or the action budget expires. To avoid oscillation, the planner prioritizes nearby high-utility inspection first, next targets the top unseen-room frontier while unvisited rooms remain, and otherwise chooses the best uniform frontier or inspection pose. \emph{Observed only} runs identical uniform scoring ($w(\bm x)=1$) without~$B_t$, while \emph{Observed only ($R$)} adds only an outward frontier bias until $R$ spatial regions are explored.

\section{Experiments}
\label{sec:experiments}
Our evaluation tests our two hypotheses across offline completion, streaming latency, and closed-loop exploration. First (\textbf{Hypothesis~1}), we test whether accumulating unassociated FoV observations in recurrent memory matches explicit cross-view object tracking when recalling previously seen furniture and predicting unseen structure. Second (\textbf{Hypothesis~2}), we isolate which components of the completion belief namely, number of rooms~$R$, spatial room layouts, or coarse 3D furniture boxes, enable faster furniture discovery than frontier-based exploration.

\subsection{Setup and Baselines}
In ProcTHOR~\cite{deitke2022procthor}, we sample trajectories across 8,870 training and 980 validation apartments using coverage-expert~\cite{kueble2025learning} and random exploration policies. Each view supplies visible objects, walls/doors, spatial relations, within-frame room groups, and number of rooms~$R$ (alongside ablations adding floor area~$A$ or removing priors altogether). Across all experiments, we allocate $R_{\max}=10$ room slots and $M=16$ furniture slots per room.

To test the value of tracker-free memory, we compare \textbf{Local-Seq} against three baselines spanning tracking and temporal history: \textbf{Local-Single}, which drops temporal memory and predicts from the current FoV graph alone; \textbf{Persistent-ID-Seq}, which pairs sequence memory with persistent cross-view room IDs; and \textbf{Accumulated Graph}, an oracle baseline that merges all past FoV graphs using ground-truth object and room IDs into a single graph, then encodes and decodes it directly in place of recurrent memory.

\subsection{Offline Completion Accuracy}
We evaluate matched completion across 1,546 validation trajectories (773 held-out apartments) using Hungarian matching and report recall separately on previously seen (\emph{Seen}) vs.\ never-seen (\emph{Unseen}) furniture alongside overall F1, room centroid error, and GOSPA~\cite{rahmathullah2017gospa}, a set-level metric combining 3D room-geometry errors (up to a $2$\,m mismatch cutoff) with penalties for missed or hallucinated rooms (lower is better; Table~\ref{tab:offline-completion}).

\subsubsection{Tracker-Free Memory vs.\ Explicit Cross-View Tracking}
Even without cross-view tracking, \textbf{Local-Seq ($R$)} matches the oracle \textbf{Accumulated Graph} baseline at remembering previously seen furniture (69.9\% vs.\ 70.6\% in Table~\ref{tab:offline-completion}) while predicting substantially more never-seen furniture (40.9\% vs.\ 27.6\% recall; 65.9\% vs.\ 63.2\% overall F1; 98.8\% vs.\ 94.6\% room classification accuracy). Restricting seen-room queries to tracked room tokens in \textbf{Persistent-ID-Seq} lowers overall room centroid error (1.50\,m vs.\ 2.00\,m) but limits unseen furniture recall (31.7\% vs.\ 40.9\%), while unseen room centroid error remains $\sim$4.5\,m across all multi-view models.

\subsubsection{Role of Temporal Memory and Priors}
Removing temporal memory degrades performance sharply (Table~\ref{tab:offline-completion}): the single-frame baseline (\textbf{Local-Single}) loses track of previously visited furniture (45.8\%--48.5\% seen recall) and exhibits larger room localization errors (3.26--3.30\,m). Adding floor area~$A$ slightly boosts F1 (+3.0\,pp for Local-Seq, though hurting Persistent-ID-Seq), whereas removing $R$ and $A$ (\emph{None}) preserves room classification accuracy (99.0\%) but leaves remaining rooms unconstrained, more than doubling unmatched false positives in empty slots (53.5\% vs.\ 22.5\%) and lowering F1 to 47.0\%. Predicted uncertainty scales correlate well with localization error ($r=0.54\text{--}0.66$), while unseen 3D furniture IoU stays low ($\le 0.013$), setting up Hypothesis~2: whether coarse room structure suffices for closed-loop exploration.
\begin{table}[t]
\centering
\caption{Matched unanchored completion across 1,546 trajectories}\label{tab:offline-completion}
{\footnotesize
\setlength{\tabcolsep}{2.1pt}
\begin{tabular}{llrrrrr}
\toprule
 & & \multicolumn{2}{c}{Ex.\,Rec.\,($\uparrow$)} & & & \\
\cmidrule(lr){3-4}
Priors & Variant & Seen & Unseen & Tot.\,F1 & GOSPA\,$\downarrow$ & Room\,(m)\\
\midrule
$A, R$ & Accumulated Graph & 70.9\% & 28.9\% & 63.6\% & 3.402 & 1.49\\
$A, R$ & Local-Single & 45.8\% & 39.3\% & 55.6\% & 3.599 & 3.30\\
$A, R$ & Persistent-ID-Seq & 58.3\% & 29.2\% & 57.9\% & 3.392 & 1.57\\
$A, R$ & Local-Seq & 72.4\% & 44.8\% & 68.9\% & 3.417 & 2.07\\
\midrule
$R$ & Accumulated Graph & 70.6\% & 27.6\% & 63.2\% & 3.305 & 1.44\\
$R$ & Local-Single & 48.5\% & 45.9\% & 60.8\% & 3.660 & 3.26\\
$R$ & Persistent-ID-Seq & 68.9\% & 31.7\% & 63.9\% & 3.345 & 1.50\\
$R$ & \textbf{Local-Seq} & 69.9\% & 40.9\% & 65.9\% & 3.371 & 2.00\\
\midrule
None & Local-Seq & 59.3\% & 31.8\% & 47.0\% & 3.397 & 2.04\\
\bottomrule
\end{tabular}\par}
\smallskip
\parbox{\columnwidth}{\footnotesize\raggedright
Ex.\,Rec.: existence recall on previously seen and never-seen furniture ($\uparrow$); Tot.\,F1: all matched slots; Room: centroid error ($\downarrow$,\,m). Unseen 3D IoU is 0.006--0.013 across all rows. \textbf{Accumulated Graph} retains high Seen recall via exact IDs but trails on Unseen recall, whereas \textbf{Local-Single} loses Seen recall despite strong Unseen recall. \textbf{Local-Seq} matches Accumulated Graph on Seen recall while keeping high Unseen recall for the best Tot.\,F1; \textbf{Persistent-ID-Seq} lags in Unseen recall, showing that allowing all room queries to attend across the full history improves prediction.}
\end{table}
\subsection{Streaming Inference}
To keep closed-loop exploration responsive as trajectories grow, belief updates must stay fast. On an NVIDIA RTX 3080 Ti (FP32) over a 151-step trajectory (765 tokens), incremental streaming with the 3.21\,M-parameter model (including the auxiliary dense-map head) runs in 1.26\,s versus 62.92\,s for full-prefix replay ($49.9\times$ speedup; median 8.36\,ms/step, 1,096\,ms vs.\ 8.36\,ms at step 151, 41.4\,MiB peak VRAM), with decoder key/value projections taking only 0.09\,ms (1.1\%) at step 151.

\subsection{Closed-Loop Exploration}
We evaluate closed-loop exploration over a fixed budget of $T=150$ actions across 100 unseen apartments under $3$\,m depth ($300\times 300$ RGB-D, $90^\circ$ FoV, $0.25$\,m grid, $L_0=4$). Furniture counts as discovered once it covers at least 100 pixels in a depth frame; we report visited rooms (\emph{Rooms}), final coverage $F(T)$, and normalized coverage $\mathrm{AUC}=\frac{1}{T}\sum_{a=0}^{T-1}F(a)$.

Across this benchmark (Table~\ref{tab:nbv}), \mbox{Local-Seq} ($R$) accelerates furniture discovery over \emph{Observed only} ($73.59\%$ vs.\ $71.55\%$ AUC, $p<0.05$) and visits more rooms ($90.5\%$ vs.\ $88.8\%$). Because smaller apartments already saturate within 150 steps at $3$\,m depth, these gains arise in multi-room layouts where anticipating unseen rooms guides doorway transitions earlier.

Comparing against \emph{Observed only ($R$)}, \emph{Furn-only} (guiding solely with \mbox{Local-Seq} ($R$) furniture predictions while omitting room guidance), and prior-free \mbox{Local-Seq} (\emph{None}) isolates the source of this gain: giving scalar~$R$ to unguided exploration has no effect ($71.49\%$ vs.\ $71.55\%$ AUC), and \emph{Furn-only} drops back to observed-only performance ($71.55\%$ AUC, $86.52\%$ Final). In contrast, \mbox{Local-Seq} without~$R$ matches the AUC of \mbox{Local-Seq} ($R$) ($73.53\%$, $p<0.05$ over \emph{Observed only}) and reaches $88.69\%$ final coverage, confirming Hypothesis~2: spatial room predictions drive multi-room exploration, with number of rooms~$R$ or furniture boxes having lower effect in the pilot evaluations.
\begin{table}[t]
\centering
\caption{Closed-loop exploration across 100 unseen apartments ($3$\,m sensing, 100-px threshold, $T=150$ actions).}
\label{tab:nbv}
{\small
\setlength{\tabcolsep}{1.4pt}
\begin{tabular}{lllrrr}
\toprule
Planner & Completion & Priors & Rooms & AUC & Final\\
\midrule
Observed only & -- & None & 88.8\% & 71.55\% & 86.52\%\\
Observed only & -- & $R$ & 88.4\% & 71.49\% & 86.46\%\\
\midrule
Furn-only & Local-Seq(ours) & $R^*$ & 88.8\% & 71.55\% & 86.52\%\\
\midrule
Graph-guided & Local-Single & $R$ & \textbf{91.3\%} & 73.33\% & 88.09\%\\
Graph-guided & Local-Seq & None & 91.0\% & 73.53\% & \textbf{88.69\%}\\
Graph-guided & \textbf{Local-Seq} & $R$ & 90.5\% & \textbf{73.59\%} & 87.83\%\\
\bottomrule
\end{tabular}\par}
\smallskip
\parbox{\columnwidth}{\footnotesize\raggedright
Fixed $T=150$ action budget; Rooms: fraction of visited rooms. $R^*$: $R$ passed only to completion model, not planner (furniture-only guidance). Adding scalar $R$ (\textbf{Observed only ($R$)}) or predicted furniture boxes alone (\textbf{Furn-only}) fails to improve over \textbf{Observed only}. Only graph-guided \textbf{Local-Seq} significantly raises AUC---both with ($73.59\%$) and without ($73.53\%$) prior~$R$ ($p<0.05$)---confirming that predicted room layouts drive multi-room discovery.}
\end{table}

\section{Ongoing Work}
Our current evaluation relies primarily on simulator-supplied FoV graphs and known number of rooms~$R$, while unseen furniture geometry remains coarse (3D IoU $\leq 0.013$).
The closed-loop performance of \mbox{Local-Seq} (\emph{None}), despite lower offline F1 (Table~\ref{tab:offline-completion}), motivates inferring room count directly from partial observations.
We will extend the evaluation across all 980 validation apartments, systematically isolating the contributions of room-layout geometry, furniture counts, metric furniture predictions, and predictive uncertainty to exploration.

To reduce dependence on privileged simulator inputs, we will construct online FoV graphs from RGB-D observations and evaluate robustness to noisy semantic categories, partial bounding boxes, and imperfect room groupings.
Physical mobile robot experiments will assess the feasibility of predictive graph-guided exploration under real-world perception and navigation constraints.

\section{Conclusion}
We introduced \mbox{HSGC-Explore}, a streaming framework for hierarchical scene graph completion and active exploration from unassociated field-of-view (FoV) graphs. Without cross-view tracking, it aggregates within-frame room groups into associative memory and decodes calibrated, evidential room and furniture beliefs conditioned solely on the number of rooms. Our evaluation shows that spatial room-layout predictions, rather than scalar number of rooms or furniture coordinates alone, drive multi-room exploration. Next, we will scale to 980 homes using RGB-D observation-derived FoV graphs and deploy physical-robot experiments.

\section{Acknowledgments}
The authors gratefully acknowledge the access to the Bender cluster of the University of Bonn and the support provided by the HPC@HRZ Team.
\balance
\bibliographystyle{plainnat}
\bibliography{references}
\end{document}

%% file: figures/rss_hsg_world_loop_tikz.tex
{\renewcommand{\sfdefault}{cmss}\renewcommand{\bfdefault}{bx}\fontfamily{cmss}\selectfont
\definecolor{ink}{HTML}{223044}%
\definecolor{linegray}{HTML}{B9C4D2}%
\definecolor{panelgray}{HTML}{F6F8FA}%
\definecolor{unseengray}{HTML}{EBEEF2}%
\definecolor{inputblue}{HTML}{E6F0FB}%
\definecolor{freespace}{HTML}{F2F7FD}%
\definecolor{memoryblue}{HTML}{D7E5F6}%
\definecolor{memline}{HTML}{2B5C9B}%
\definecolor{obsblue}{HTML}{2563EB}%
\definecolor{roompeach}{HTML}{FDF0E4}%
\definecolor{predorange}{HTML}{D96B27}%
\definecolor{pathgreen}{HTML}{0F766E}%
\begin{tikzpicture}[
  x=1cm, y=1cm,
  font=\sffamily\fontsize{6.6}{7.6}\selectfont,
  text=ink,
  title/.style={font=\sffamily\bfseries\fontsize{7.0}{7.8}\selectfont, text=ink},
  panel/.style={draw=linegray, fill=panelgray, rounded corners=1.4mm, line width=0.6pt},
  obsnode/.style={draw=obsblue!85, fill=inputblue, rounded corners=0.9mm, line width=0.65pt,
    inner xsep=1.2mm, inner ysep=0.55mm, minimum height=3.5mm},
  prednode/.style={draw=predorange!90, densely dashed, fill=roompeach, rounded corners=0.9mm, line width=0.65pt,
    inner xsep=1.2mm, inner ysep=0.55mm, minimum height=3.5mm},
  flow/.style={-{Stealth[length=2.1mm,width=1.5mm]}, draw=ink, line width=0.8pt},
  loopflow/.style={-{Stealth[length=2.2mm,width=1.6mm]}, draw=pathgreen, line width=0.9pt},
]


  \node[title] at (1.15, 4.66) {FoV observation};

  \begin{scope}
    \clip[rounded corners=1.2mm] (0.25, 2.66) rectangle (2.05, 4.48);
    \node[anchor=center, inner sep=0pt] at (1.15, 3.57)
      {\includegraphics[width=1.82cm,height=1.82cm]{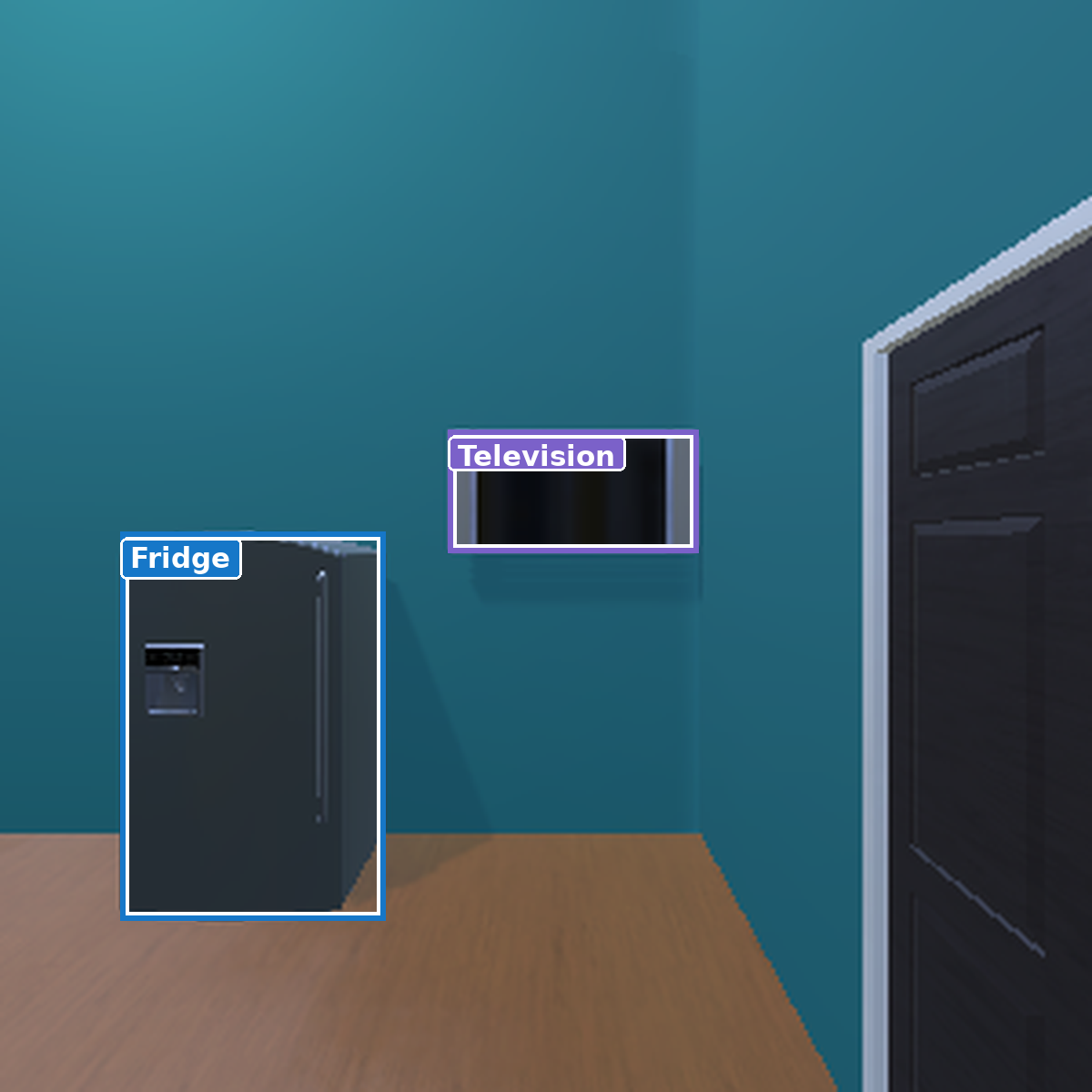}};
  \end{scope}
  \draw[draw=obsblue!70, rounded corners=1.2mm, line width=0.75pt]
    (0.25, 2.66) rectangle (2.05, 4.48);

  \draw[draw=memline!75, fill=memoryblue!55, rounded corners=1.4mm, line width=0.7pt]
    (2.60, 2.90) rectangle (3.86, 4.42);
  \node[title] at (3.23, 4.22) {HSGC};
  \draw[linegray] (2.72, 4.06) -- (3.74, 4.06);

  \fill[memline!22, rounded corners=0.35mm] (2.80, 3.82) rectangle (3.66, 3.98);
  \fill[memline!42, rounded corners=0.35mm] (2.80, 3.62) rectangle (3.66, 3.78);
  \fill[memline!68, rounded corners=0.35mm] (2.80, 3.42) rectangle (3.66, 3.58);
  \fill[memline!92, rounded corners=0.35mm] (2.80, 3.22) rectangle (3.66, 3.38);
  \node[font=\sffamily\fontsize{5.4}{6}\selectfont, text=memline!95] at (3.23, 3.04)
    {memory $\mathcal{M}_t$};

  \draw[-{Stealth[length=1.4mm,width=1.1mm]}, draw=memline!85, line width=0.55pt]
    (3.03, 4.42) to[out=135, in=45, looseness=2.4] (3.43, 4.42);

  \node[draw=memline!60, fill=inputblue!85, rounded corners=1mm, line width=0.6pt,
        inner xsep=1.35mm, inner ysep=0.5mm, font=\sffamily\fontsize{5.8}{6.5}\selectfont]
    (prior) at (3.23, 2.46) {Prior: $R$ rooms};
  \draw[flow] (prior.north) -- (3.23, 2.90);

  \draw[flow] (2.05, 3.62) -- (2.60, 3.62);
  \draw[flow] (3.86, 3.62) -- (4.38, 3.62);

  \node[title] at (6.46, 4.66) {Scene belief $B_t$};
  \draw[panel] (4.38, 2.44) rectangle (8.54, 4.48);

  \node[draw=ink!55, fill=white, rounded corners=1mm, line width=0.6pt,
        inner xsep=1.6mm, inner ysep=0.5mm, font=\sffamily\bfseries\fontsize{6.0}{6.8}\selectfont]
    (apt) at (6.46, 4.22) {Apartment};

  \node[obsnode, font=\sffamily\bfseries\fontsize{5.9}{6.6}\selectfont] (kitchen) at (5.40, 3.56) {Kitchen};
  \node[obsnode, font=\sffamily\fontsize{5.8}{6.5}\selectfont] (fridge) at (4.94, 2.76) {Fridge};
  \node[obsnode, font=\sffamily\fontsize{5.8}{6.5}\selectfont] (tv)     at (5.86, 2.76) {TV};

  \node[prednode, font=\sffamily\bfseries\fontsize{5.9}{6.6}\selectfont] (bedroom) at (7.52, 3.56) {Bedroom};
  \node[prednode, font=\sffamily\fontsize{5.8}{6.5}\selectfont] (bed) at (7.10, 2.76) {Bed};
  \node[prednode, font=\sffamily\fontsize{5.6}{6.4}\selectfont, inner xsep=1.1mm] (etc) at (7.96, 2.76) {$\dots$};

  \draw[draw=ink!55, line width=0.65pt] (apt.south) -- (6.46, 3.94);
  \draw[draw=obsblue!85, line width=0.7pt] (6.46, 3.94) -| (kitchen.north);
  \draw[draw=obsblue!85, line width=0.65pt] (kitchen.south) -- (5.40, 3.15);
  \draw[draw=obsblue!85, line width=0.65pt] (5.40, 3.15) -| (fridge.north);
  \draw[draw=obsblue!85, line width=0.65pt] (5.40, 3.15) -| (tv.north);

  \draw[draw=predorange!90, densely dashed, line width=0.7pt] (6.46, 3.94) -| (bedroom.north);
  \draw[draw=predorange!90, densely dashed, line width=0.65pt] (bedroom.south) -- (7.52, 3.15);
  \draw[draw=predorange!90, densely dashed, line width=0.65pt] (7.52, 3.15) -| (bed.north);
  \draw[draw=predorange!90, densely dashed, line width=0.65pt] (7.52, 3.15) -| (etc.north);

  \node[title] at (4.79, 2.08) {Belief-guided planning};

  \draw[draw=linegray, fill=unseengray, rounded corners=1.4mm, line width=0.6pt]
    (2.10, 0.14) rectangle (7.48, 1.90);

  \fill[freespace] (2.26, 0.22) rectangle (4.02, 1.80);

  \begin{scope}
    \clip (2.26, 0.22) rectangle (4.02, 1.80);
    \fill[obsblue!18] (3.04, 0.95) -- (2.26, 1.70) arc[start angle=128, end angle=186, radius=1.22] -- cycle;
    \draw[draw=obsblue!45, line width=0.45pt] (3.04, 0.95) -- (2.26, 1.70);
    \draw[draw=obsblue!45, line width=0.45pt] (3.04, 0.95) -- (2.26, 0.83);
  \end{scope}

  \draw[draw=ink, line width=1.1pt]
    (4.02, 1.26) -- (4.02, 1.80) -- (2.26, 1.80) -- (2.26, 0.22) -- (4.02, 0.22) -- (4.02, 0.78);

  \draw[draw=obsblue!85, dash pattern=on 1.3pt off 0.9pt, line width=1.05pt]
    (4.02, 0.78) -- (4.02, 1.26);

  \filldraw[draw=obsblue!90, fill=inputblue, line width=0.6pt, rounded corners=0.3mm]
    (2.36, 1.42) rectangle (2.78, 1.72);
  \node[font=\sffamily\fontsize{5.2}{5.8}\selectfont, text=ink] at (2.57, 1.28) {Fridge};

  \filldraw[draw=obsblue!90, fill=inputblue, line width=0.6pt, rounded corners=0.3mm]
    (2.34, 0.63) rectangle (2.48, 1.11);
  \node[font=\sffamily\fontsize{5.2}{5.8}\selectfont, text=ink] at (2.60, 0.45) {TV};

  \draw[draw=pathgreen!80, line width=0.85pt]
    (3.36, 0.34) to[out=120, in=300] (3.04, 0.95);

  \filldraw[draw=predorange!85, fill=roompeach!85, densely dashed, rounded corners=1.4mm, line width=0.7pt]
    (4.22, 0.30) rectangle (5.98, 1.76);
  \node[font=\sffamily\bfseries\fontsize{5.6}{6.2}\selectfont, text=predorange!95]
    at (5.10, 1.60) {Bedroom?};

  \fill[pathgreen!14] (4.60, 1.02) -- (5.28, 1.48) -- (5.32, 0.70) -- cycle;

  \filldraw[draw=predorange!90, fill=roompeach!35, densely dashed, rounded corners=0.5mm, line width=0.65pt]
    (5.04, 0.80) rectangle (5.84, 1.36);
  \node[font=\sffamily\fontsize{5.4}{6}\selectfont, text=predorange!95]
    at (5.44, 1.08) {Bed};

  \draw[-{Stealth[length=2.1mm,width=1.5mm]}, draw=pathgreen, densely dashed, line width=1.0pt]
    (3.04, 0.95) .. controls (3.52, 1.06) and (3.96, 1.04) .. (4.55, 1.02);

  \filldraw[draw=pathgreen, fill=white, line width=0.8pt] (4.60, 1.02) circle (0.075);
  \node[font=\sffamily\bfseries\fontsize{5.6}{6.2}\selectfont, text=pathgreen] at (4.60, 0.76) {$v^\star$};

  \filldraw[draw=ink, fill=obsblue, line width=0.55pt] (3.04, 0.95) circle (0.08);
  \fill[white] (2.98, 0.96) -- (3.09, 1.00) -- (3.08, 0.89) -- cycle;

  \begin{scope}[shift={(6.14, 1.34)}, font=\sffamily\fontsize{5.6}{6.2}\selectfont]
    \filldraw[draw=obsblue!85, fill=inputblue, line width=0.55pt, rounded corners=0.3mm]
      (0.00, -0.07) rectangle (0.24, 0.09);
    \node[anchor=west] at (0.28, 0.01) {Observed};

    \filldraw[draw=predorange!90, fill=roompeach, dash pattern=on 1.3pt off 0.8pt, line width=0.55pt, rounded corners=0.3mm]
      (0.00, -0.40) rectangle (0.24, -0.24);
    \node[anchor=west] at (0.28, -0.32) {Predicted};

    \draw[-{Stealth[length=1.6mm,width=1.1mm]}, draw=pathgreen, densely dashed, line width=0.85pt]
      (0.00, -0.66) -- (0.28, -0.66);
    \node[anchor=west] at (0.28, -0.66) {Planned};

    \draw[draw=obsblue!85, dash pattern=on 1.3pt off 0.9pt, line width=1.0pt]
      (0.00, -0.99) -- (0.24, -0.99);
    \node[anchor=west] at (0.28, -0.99) {Frontier};
  \end{scope}

  \draw[flow, rounded corners=1.0mm]
    (8.54, 3.62) -- (8.78, 3.62) -- (8.78, 1.02) -- (7.48, 1.02);

  \draw[loopflow, rounded corners=1.0mm]
    (2.10, 1.02) -- (1.15, 1.02) -- (1.15, 2.66);
  \node[align=center, font=\sffamily\bfseries\fontsize{5.6}{6.5}\selectfont, text=pathgreen]
    at (1.10, 0.54) {Navigate \&\\observe next step};

\end{tikzpicture}%
}

%% file: figures/rss_completion_architecture_tikz.tex
{\renewcommand{\sfdefault}{cmss}\renewcommand{\bfdefault}{bx}\fontfamily{cmss}\selectfont
\definecolor{ink}{HTML}{223044}%
\definecolor{linegray}{HTML}{B9C4D2}%
\definecolor{panelgray}{HTML}{F6F8FA}%
\definecolor{inputblue}{HTML}{E9F1FA}%
\definecolor{tokenblue}{HTML}{E0EAF6}%
\definecolor{memoryblue}{HTML}{D7E5F6}%
\definecolor{roompeach}{HTML}{F8EBDF}%
\definecolor{furngreen}{HTML}{E4F0E9}%
\definecolor{memline}{HTML}{315B92}%
\begin{tikzpicture}[
  font=\sffamily\small, text=ink,
  panel/.style={draw=linegray, fill=panelgray, rounded corners=2mm, line width=.6pt},
  title/.style={font=\sffamily\bfseries\small},
  block/.style={draw=linegray, rounded corners=1mm, line width=.6pt,
    align=center, minimum height=8.8mm, inner xsep=0pt, inner ysep=1.2mm},
  wide/.style={block,text width=44mm},
  narrow/.style={block,text width=21mm,font=\sffamily\footnotesize},
  flow/.style={-{Stealth[length=2.5mm,width=1.8mm]},draw=ink,line width=1pt},
  memory bus/.style={draw=memline,densely dashed,line width=1pt},
  read memory/.style={memory bus,-{Stealth[length=2.5mm,width=1.8mm]}}
]
  \foreach \x/\heading in {0/Encode and remember,6/Complete rooms,12/Complete furniture per room} {
    \draw[panel] (\x-2.55,-3.38) rectangle (\x+2.55,3.26);
    \node[title] at (\x,2.96) {\heading};
    \draw[linegray] (\x-2.28,2.71) -- (\x+2.28,2.71);
  }

  \node[narrow,fill=inputblue] (fov) at (-1.16,2.13)
    {\textbf{FoV graph}\\{\scriptsize $\mathcal G_t^{\mathrm{FoV}}$}};
  \node[narrow,fill=inputblue] (prior) at (1.16,2.13)
    {\textbf{Prior $R$}\\{\scriptsize number of rooms}};
  \node[narrow,fill=white] (gnn) at (-1.16,.905)
    {\textbf{Graph encoder}\\{\scriptsize rel. mean + GRU}};
  \node[narrow,fill=white] (global) at (1.16,.905)
    {\textbf{Prior MLP}\\{\scriptsize global token}};
  \node[narrow,fill=white] (group) at (-1.16,-.42)
    {\textbf{Group pooling}\\{\scriptsize via attention}};
  \node[wide,fill=tokenblue] (tokens) at (0,-1.545)
    {\textbf{Observation tokens} $\bm Z_t$\\{\scriptsize global, group, and entity tokens}};
  \node[wide,fill=memoryblue] (cache) at (0,-2.77)
    {\textbf{Observation memory}\\{\scriptsize update $\mathcal M_{t-1}$ with $\bm Z_t$}};

  \draw[flow] (fov) -- (gnn);
  \draw[flow] (gnn) -- (group);
  \draw[flow] (gnn.east) -- (gnn.east -| tokens.north) -- (tokens.north);
  \draw[flow] (prior) -- (global);
  \draw[flow] (group.south) -- (group.south |- tokens.north);
  \draw[flow] (global.south) -- (global.south |- tokens.north);
  \draw[flow] (tokens) -- (cache);

  \node[wide,fill=roompeach] (roomq) at (6,2.13)
    {\textbf{Room queries} $\bm q^{(0)}_r$\\{\scriptsize one query per room slot}};
  \node[wide,fill=white] (roomcross) at (6,.63)
    {\textbf{Cross-attention}\\{\scriptsize read history tokens indexed by $\mathcal S_{t,r}$}};
  \node[wide,fill=white] (roomself) at (6,-.93)
    {\textbf{Room self-attention}\\{\scriptsize exchange context across room slots}};
  \node[wide,fill=roompeach] (roomheads) at (6,-2.77)
    {\textbf{Room prediction heads}\\{\scriptsize type, center, axes, orientation}};
  \draw[flow] (roomq) -- (roomcross);
  \draw[flow] (roomcross) -- (roomself);
  \draw[flow] (roomself) -- (roomheads);

  \node[wide,fill=furngreen] (furnq) at (12,2.13)
    {\textbf{Furniture queries}\\{\scriptsize slot $\bm q^{(0)}_{r,m}$ + room latent $\bm q_{t,r}$}};
  \node[wide,fill=white] (furncross) at (12,.63)
    {\textbf{Cross-attention}\\{\scriptsize read the full encoded history}};
  \node[wide,fill=white] (furnself) at (12,-.93)
    {\textbf{Within-room self-attention}\\{\scriptsize exchange context across furniture slots}};
  \node[wide,fill=furngreen] (furnheads) at (12,-2.77)
    {\textbf{Furniture prediction heads}\\{\scriptsize existence, class, world-frame 3D box}};
  \draw[flow] (furnq) -- (furncross);
  \draw[flow] (furncross) -- (furnself);
  \draw[flow] (furnself) -- (furnheads);
  \draw[flow] (roomself.east) -- (9,-.93) -- (9,2.13)
    node[midway,fill=panelgray,inner sep=2pt] {$\bm q_{t,r}$} -- (furnq.west);

  \draw[read memory] (cache.south) -- (0,-3.77) -- (15,-3.77)
    |- (furncross.east);
  \draw[read memory] (3,-3.77) |- (roomcross.west);
  \fill[memline] (3,-3.77) circle[radius=1.2pt];
  \node[below,text=memline,font=\sffamily\small] at (7.5,-3.79)
    {Shared encoded observation history $\widetilde{\bm Z}_{1:t}$};
\end{tikzpicture}%
}